\documentclass[10pt,twocolumn]{article}
\usepackage[margin=0.68in]{geometry}
\usepackage{newtxtext,newtxmath,microtype}
\usepackage{amsmath,graphicx,booktabs,tabularx,enumitem}
\usepackage{placeins,balance}
\usepackage[colorlinks=true,allcolors=blue!55!black]{hyperref}
\usepackage[font=small,labelfont=bf]{caption}
\setlist{nosep,leftmargin=*}
\title{Adaptive Policy Orchestration Across Temporal Boundaries in BVR Air-Combat Simulation}
\author{Haocheng Sun\\School of Artificial Intelligence, Beijing Normal University\\Beijing 100875, China\\\texttt{sunhaocheng@bupt.edu.cn}}
\date{Technical report, December 2026}
\hypersetup{pdftitle={Adaptive Policy Orchestration Across Temporal Boundaries in BVR Air-Combat Simulation},pdfauthor={Haocheng Sun}}

\begin{document}
\maketitle

\begin{abstract}
Adaptive control in multi-agent domains faces a fundamental design choice: whether to switch policies mid-episode for rapid tactical responsiveness, or between episodes in a repeated match once full-trajectory evidence is available. Switching mid-episode is notoriously brittle when candidate policies maintain private temporal state and early sensor histories remain ambiguous. We present a paired study of both temporal boundaries in a partially observed beyond-visual-range (BVR) air-combat simulator, where engagements couple radar tracking, missile employment, and defensive maneuvering. For within-episode adaptation, we distill learned and scripted policies into timed hierarchical finite-state machines (T-HFSMs) bound by an explicit shared state contract, enabling state-preserving handoffs governed by a causal sequence router and an out-of-distribution (OOD) uncertainty gate. For cross-episode adaptation, we pair episode-level Bayesian opponent inference with finite-horizon backward induction over a heterogeneous policy pool. On a 396-game held-out single-episode suite, synchronized within-episode orchestration achieves 80.43\% overall score and boosts Team~B performance to 84.34\% (vs.\ 81.06\% overall and 79.29\% on Team~B for the strongest fixed baseline). On 132 held-out best-of-three (BO3) series, cross-episode orchestration over the heterogeneous pool reaches a 92.05\% score and 91.67\% series win rate---a 9.85 percentage-point gain over the strongest fixed baseline ($\chi^2=7.579, p<0.01$). Together, our results demonstrate that the effective boundary for policy orchestration is dictated by information quality: shared temporal state makes mid-episode handoffs viable and side-balanced, whereas full-episode evidence unlocks decisive strategic gains across episodes.
\end{abstract}
\newpage

\section{Motivation and Contribution}
A single learned policy rarely dominates across diverse opponents and tactical regimes. While an adaptive policy portfolio can cover blind spots that any lone specialist misses, deploying such a portfolio raises two tightly coupled questions. First, \emph{how can a controller hand off control between stateful specialists mid-episode without discarding the temporal context the incoming policy needs?} Second, \emph{when a completed episode provides a far cleaner signal of opponent identity than partial mid-flight tracks, how should that evidence guide policy selection across a short repeated series?}

We investigate both questions in a partially observed beyond-visual-range (BVR) air-combat simulation between opposing teams. BVR engagements tightly couple radar tracks, missile launch and mid-course guidance, and defensive maneuvering, linking immediate local actions to delayed tactical outcomes~\cite{floyd2017goalreasoning} (Appendix~\ref{app:environment} summarizes the underlying motion models). This environment naturally motivates compact, inspectable controllers operating under strict kinematic and sensing constraints.

Our central contribution is a paired empirical study of policy orchestration across two temporal boundaries:
\begin{enumerate}
    \item \textbf{Within-episode orchestration:} an explicit, shared temporal state contract that enables state-preserving handoffs among timed finite-state specialists, steered by a causal sequence router with OOD gating and team-level belief synchronization.
    \item \textbf{Cross-episode orchestration:} Bayesian opponent inference combining outcome and trajectory-summary likelihoods with finite-horizon series planning at episode boundaries.
\end{enumerate}
Both mechanisms draw from a common heterogeneous portfolio but are evaluated under distinct protocols matched to their respective information regimes. We therefore report each setting separately and frame all findings strictly as controlled simulation evidence rather than operational performance claims.

\begin{figure*}[t]
\centering\includegraphics[width=.96\textwidth]{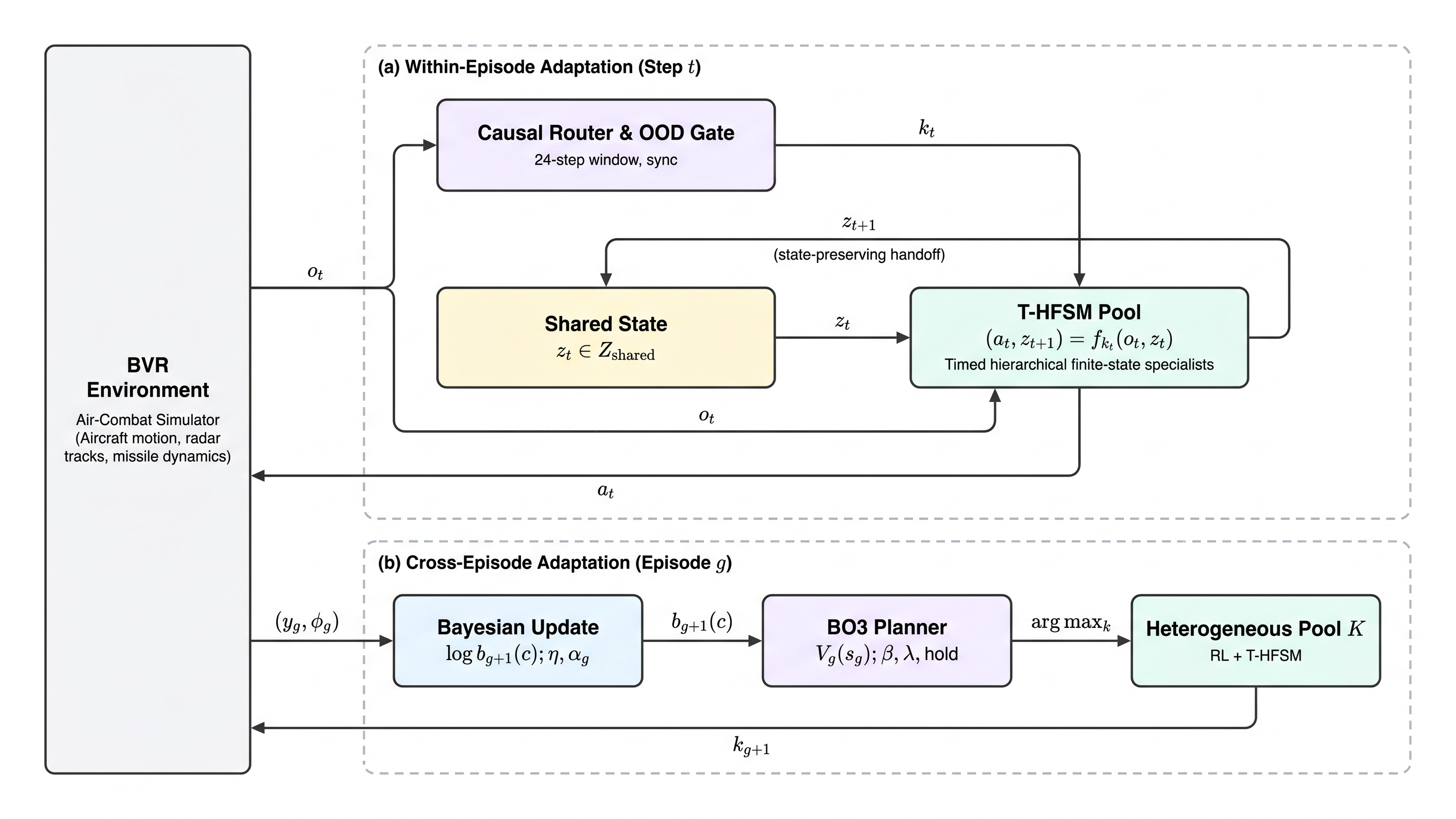}
\caption{Policy orchestration in the BVR simulation at two temporal scales. Within an episode, the causal router selects a T-HFSM specialist while preserving shared state; between episodes, Bayesian belief updates inform finite-horizon BO3 policy selection.}
\label{fig:architecture}
\end{figure*}

\section{Related Work}
\paragraph{BVR control and policy extraction.}
Prior BVR air-combat studies have explored reinforcement-learning-based maneuver planning under radar and missile constraints~\cite{floyd2017goalreasoning,hu2021bvr}. To make learned behaviors compact and auditable, policy extraction methods distill neural controllers into decision trees (e.g., VIPER and MSVIPER), soft decision trees, or interpretable rule sets~\cite{bastani2018viper,roth2022msviper,frosst2017distilling,coppens2019distilling}. Hierarchical representations such as behavior trees similarly support modular, inspectable control~\cite{iovino2022bt}. Whereas these approaches focus on representing a single policy, our within-episode formulation targets the \emph{shared temporal state} required to transfer control seamlessly between distinct stateful specialists.

\paragraph{Opponent modeling and policy orchestration.}
Adapting to unknown opponents spans learned opponent representations, Bayesian policy reuse, and risk-sensitive conservative adaptation~\cite{he2016dron,zheng2018deepbpr,fu2022gscu,milec2025abd}. Because discriminative classifiers are prone to overconfidence under distribution shift, explicit out-of-distribution (OOD) detection is essential when routing against unseen opponents~\cite{lee2018ood}. Recent work on policy orchestration contrasts classification-driven switching with return-optimizing selection in partially observed dynamic games~\cite{kalanther2026levelk}. Our work complements this line by isolating state continuity during mid-episode handoffs and contrasting it directly with outcome-conditioned planning at episode boundaries.

\section{Methods}
\subsection{Within-Episode Adaptation}
To eliminate state-reset artifacts during mid-episode switching, we represent every candidate specialist as a timed hierarchical finite-state machine (T-HFSM) operating over a unified state interface. Let $z_t \in \mathcal{Z}_{\rm shared}$ denote the explicit shared state contract, encompassing the current tactical phase, active timers, target commitment, and compact history required across all candidates. At each step $t$, the active specialist $k_t$ maps the common observation $o_t$ and shared state $z_t$ to an action and updated state:
\begin{equation}
  (a_t,z_{t+1}) = f_{k_t}(o_t,z_t), \qquad z_{t+1}\in\mathcal{Z}_{\rm shared}.
\end{equation}
Because temporal context lives explicitly in $\mathcal{Z}_{\rm shared}$ rather than inside private hidden activations, a router can switch $k_t$ mid-engagement while preserving timers and ongoing tactical commitments.

Policy selection is driven by a causal sequence classifier operating over a rolling observation window, paired with an OOD uncertainty gate that attenuates low-confidence switches. To prevent fragmented team behavior, allied agents exchange a compact belief symbol so that specialist selection and target commitments remain synchronized. We refer to this mechanism as \emph{state-preserving handoff}; numerical parity checks below verify its execution fidelity on evaluated traces.

\subsection{Cross-Episode Adaptation}
In a repeated match, completed episodes yield substantially richer opponent evidence than partial mid-flight windows. After episode $g$, the controller maintains a posterior belief $b_g(c)$ over opponent classes $c$. Given the episode outcome $y_g$, the deployed policy $k_g$, and a public-observation trajectory summary $\phi_g$, the belief update fuses an outcome likelihood with a learned summary likelihood:
\begin{equation}
\begin{aligned}
\log b_{g+1}(c) ={}& \mathrm{const} + \log b_g(c)
 + \eta\log P(y_g\mid c,k_g)\\
 &+ \alpha_g\log P_{\rm model}(c\mid\phi_g,k_g),
\end{aligned}
\end{equation}
where $\alpha_g$ is dynamically down-weighted whenever $\phi_g$ falls outside the validation distribution, guarding against overconfident updates on unfamiliar opponents. A conservative hold rule retains the current policy following a sufficiently strong episode result. Otherwise, the controller selects from a five-candidate heterogeneous pool (combining learned and rule-derived policies) by balancing expected continuation value against estimation uncertainty and switching friction.

For a best-of-three (BO3) series, continuation values are computed via finite-horizon backward induction over the remaining episodes. Letting $s_g$ denote the current series score and posterior belief, the value recursion is:
\begin{equation}
\begin{aligned}
 V_g(s_g)=\max_{k\in\mathcal{K}}\big[ &\mathbb{E}_{y_g,s_{g+1}}V_{g+1}(s_{g+1})\\
 &-\beta\sigma_k(s_g)-\lambda\mathbf{1}[k\ne k_{g-1}]\big],
\end{aligned}
\end{equation}
with terminal values defined by the series scoring rule. Here, $\beta\sigma_k(s_g)$ penalizes value uncertainty and $\lambda\mathbf{1}[k\ne k_{g-1}]$ discourages gratuitous policy churn. While this report documents the implemented architecture and full empirical outcomes, complete end-to-end reproduction requires the underlying transition models, priors, and simulator scripts, which are omitted from this public-facing release.

\subsection{Evaluation Protocol}
We preserve exact evaluation suite sizes and aggregate metrics while anonymizing internal suite, policy, and platform identifiers under neutral labels. The within-episode benchmark comprises 396 held-out single-episode games. The cross-episode BO3 benchmark comprises 132 held-out series against 33 opponent instances, including four opponent instances strictly held out from policy development (reported separately). Team~A and Team~B denote the two fixed sides. \emph{Score} denotes the mean episode or series score under the benchmark scoring rule, and \emph{win rate} denotes the fraction of wins. Because per-seed variance was not logged in the underlying evaluation records, percentages are reported as point estimates and should be interpreted relative to the stated sample sizes.

\section{Results: Within-Episode Adaptation}
\subsection{Policy Diversity and Router Selection}
\begin{figure*}[t]
\centering\includegraphics[width=.85\textwidth]{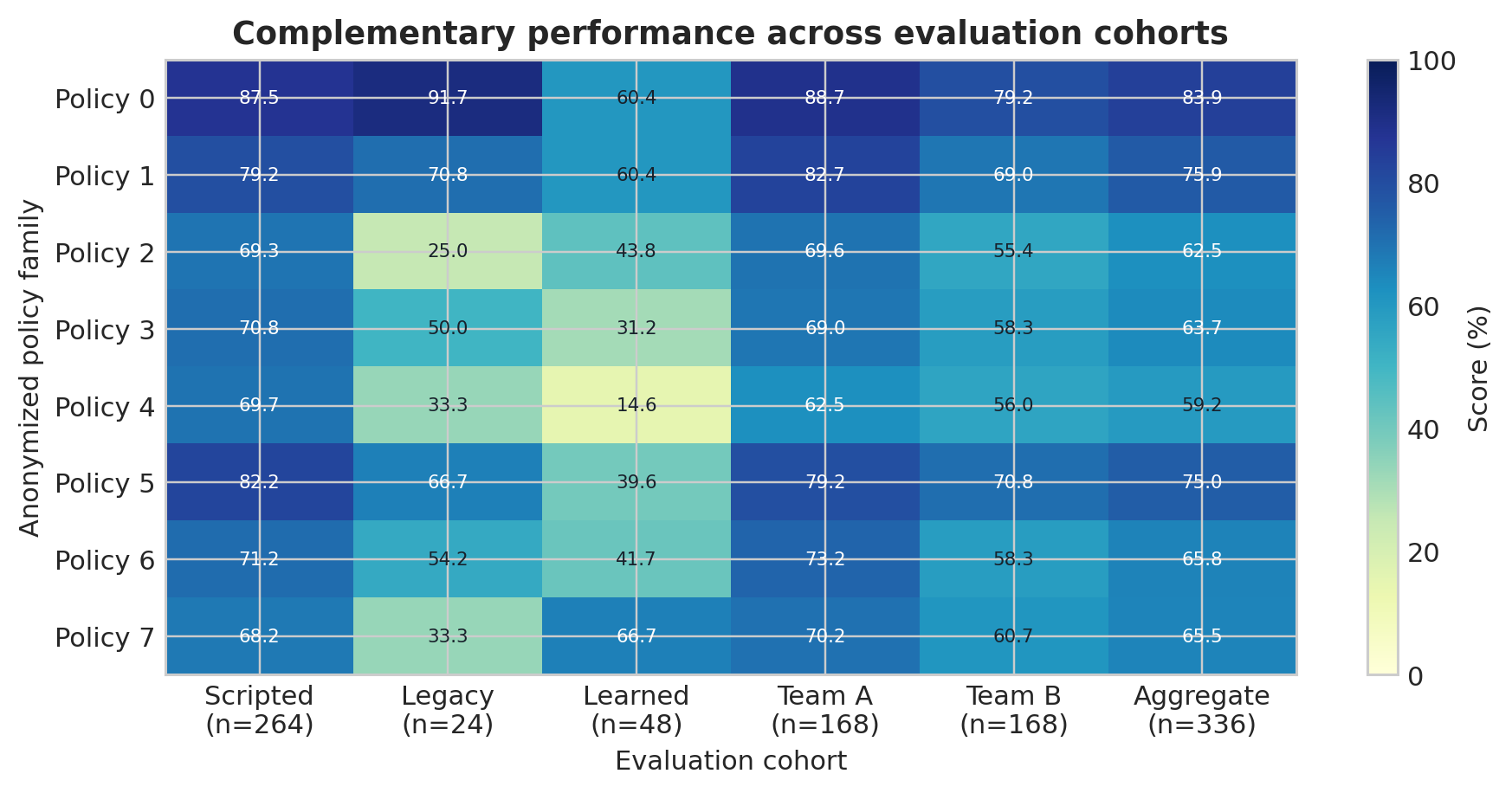}
\caption{Anonymized policy-family scores across six evaluation cohorts from the validation matrix, illustrating complementary strengths across scripted, legacy, and learned opponents.}
\label{fig:diversity}
\end{figure*}

\begin{figure*}[t]
\centering\includegraphics[width=.78\textwidth]{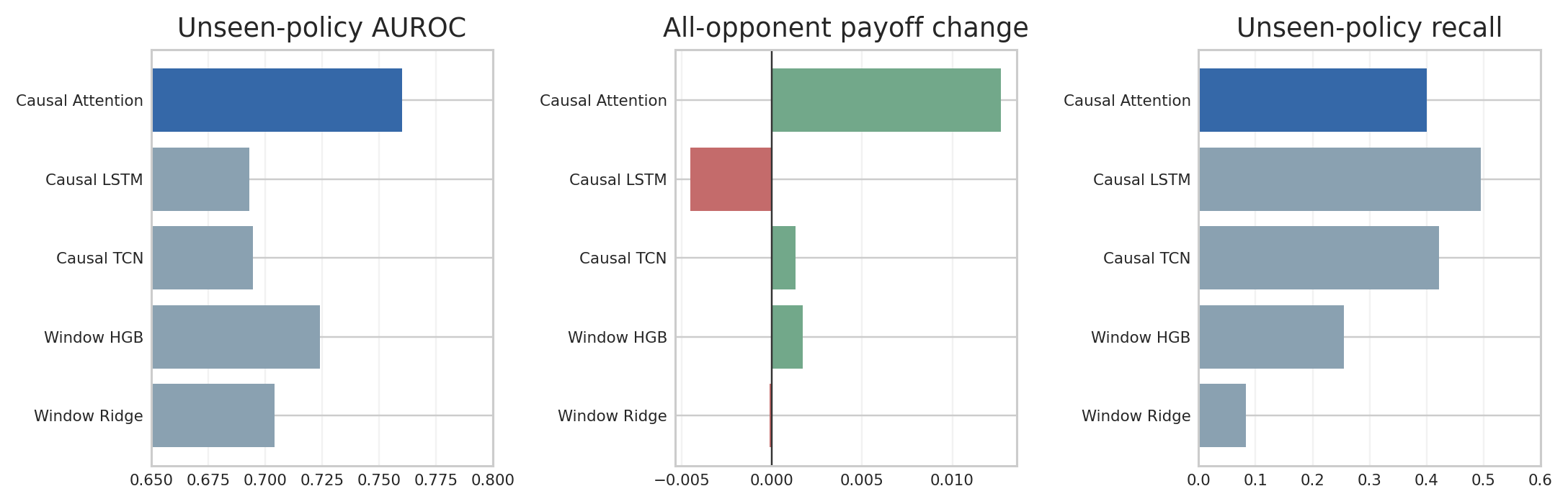}
\caption{Router discrimination (AUROC), aggregate payoff change, and unseen-policy recall corresponding to Table~\ref{tab:router}.}
\label{fig:router}
\end{figure*}

Candidate policies exhibit pronounced complementarity across evaluation cohorts (Fig.~\ref{fig:diversity}), confirming that no single specialist dominates every opponent class and motivating portfolio orchestration. To select an online router, we benchmarked five causal architectures using leave-one-learned-policy-out cross-validation over a 24-step observation window (Table~\ref{tab:router} and Fig.~\ref{fig:router}). Causal Attention achieved the highest unseen-policy AUROC (0.7600) and the largest positive payoff gains ($\Delta_{\rm all}=0.0127$, $\Delta_{\rm learned}=0.2465$), whereas Causal LSTM attained higher raw recall (0.495) at the cost of negative aggregate payoff change ($-0.0045$). We therefore adopt Causal Attention as the router that best balances discrimination against downstream tactical payoff.

\begin{table}[t]
\centering
\caption{Causal router benchmark over a 24-step observation window. $\Delta$ denotes payoff change relative to the anchor policy.}
\label{tab:router}\scriptsize
\begin{tabular}{lrrrr}\toprule
Router & AUROC & $\Delta_{\rm all}$ & $\Delta_{\rm learned}$ & Recall\\\midrule
Window Ridge & 0.7042 & $-0.0001$ & 0.1690 & 0.083\\
Window HGB & 0.7240 & 0.0017 & 0.2444 & 0.255\\
Causal TCN & 0.6946 & 0.0013 & 0.1840 & 0.422\\
Causal LSTM & 0.6931 & $-0.0045$ & 0.1812 & \textbf{0.495}\\
\textbf{Causal Attention} & \textbf{0.7600} & \textbf{0.0127} & \textbf{0.2465} & 0.401\\
\bottomrule\end{tabular}
\end{table}

\subsection{Held-Out Single-Episode Results}
\begin{figure*}[t]
\centering\includegraphics[width=.82\textwidth]{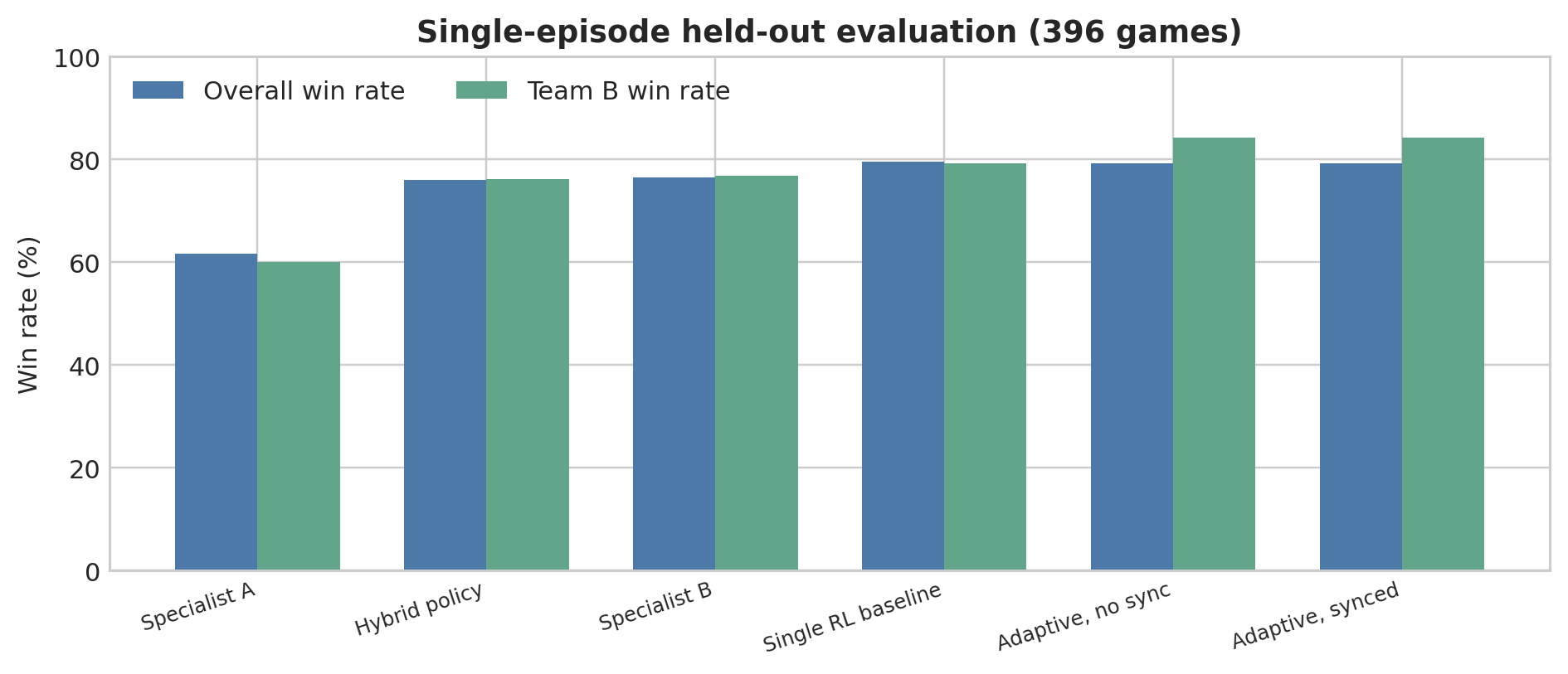}
\caption{Overall and Team~B win rates across the six within-episode controllers (396 held-out games).}
\label{fig:singleplot}
\end{figure*}

Table~\ref{tab:single} and Fig.~\ref{fig:singleplot} compare six controllers across the 396 held-out games. Synchronized within-episode orchestration achieved an 80.43\% overall score (79.29\% win rate), closely tracking the fixed learned baseline (81.06\% score, 79.55\% win rate) while delivering a substantial +5.05 percentage-point gain on Team~B (84.34\% vs.\ 79.29\%). Team-level belief synchronization also recovered full parity against held-out learned opponents (60.42\%, matching the fixed learned baseline and improving over the 54.17\% unsynchronized variant). Overall, state-preserving mid-episode handoffs yield stronger side balance without degrading baseline capability, but partial-history ambiguity prevents them from surpassing the best fixed specialist in aggregate single-episode score.

\begin{table}[t]
\centering
\caption{Held-out within-episode evaluation (396 games). All entries are percentages.}
\label{tab:single}\scriptsize
\begin{tabular}{lrrrr}\toprule
Policy family & Win & Score & Team B & Held-out learned\\\midrule
Specialist A & 61.62 & 63.51 & 60.10 & 50.00\\
Hybrid policy & 76.01 & 77.40 & 76.26 & 37.50\\
Specialist B & 76.52 & 77.53 & 76.77 & 41.67\\
Fixed learned baseline & \textbf{79.55} & \textbf{81.06} & 79.29 & \textbf{60.42}\\\midrule
Adaptive, no sync & 79.29 & 80.43 & \textbf{84.34} & 54.17\\
\textbf{Adaptive, synchronized} & 79.29 & 80.43 & \textbf{84.34} & \textbf{60.42}\\
\bottomrule\end{tabular}
\end{table}

\section{Results: Cross-Episode Adaptation}
\begin{figure*}[t]
\centering\includegraphics[width=.91\textwidth]{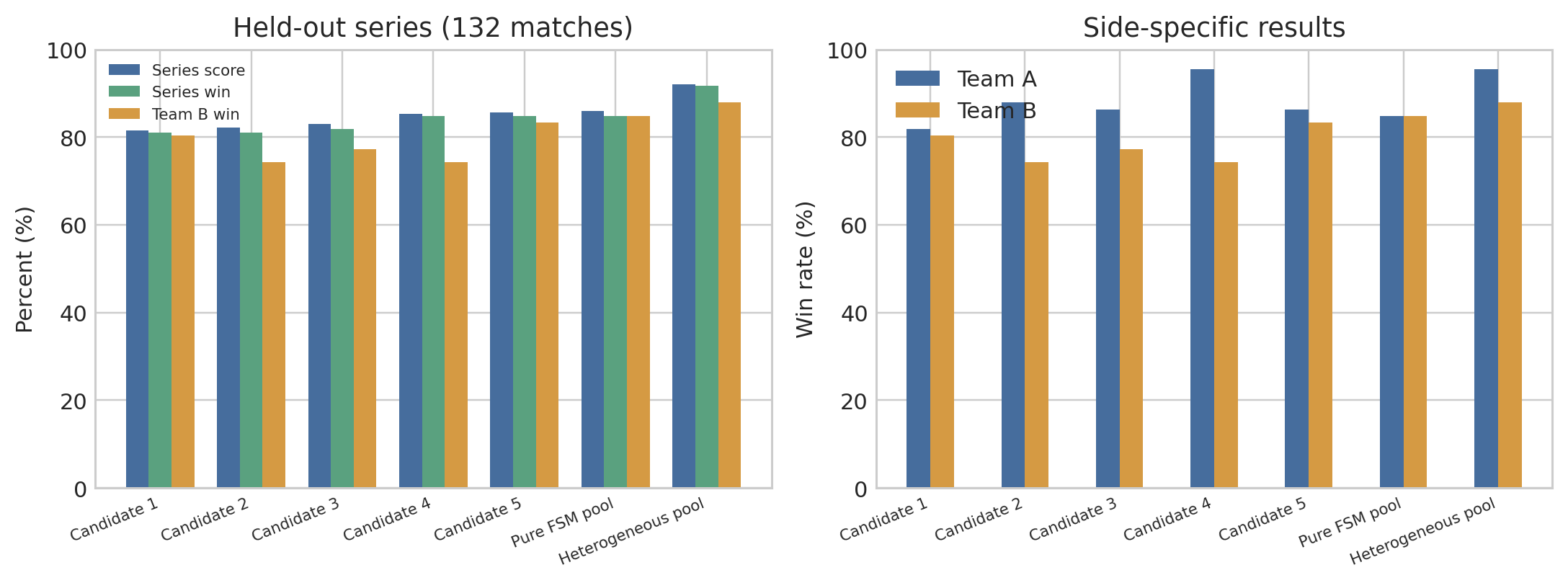}
\caption{BO3 series performance by policy family (left) and explicit Team~A / Team~B breakdown (right).}
\label{fig:bo3}
\end{figure*}

In stark contrast to single-episode switching, shifting orchestration to the episode boundary unlocks decisive gains. Table~\ref{tab:bo3} and Fig.~\ref{fig:bo3} evaluate five fixed candidates, a pure finite-state pool, and the full heterogeneous pool across 132 held-out BO3 series. The heterogeneous pool achieved a 92.05\% series score and 91.67\% series win rate---outperforming the fixed baseline (81.82\% win rate) by 9.85 percentage points. On paired series outcomes against that baseline, the heterogeneous controller recorded 16 discordant wins against 3 discordant losses (continuity-corrected McNemar $\chi^2=7.579, p<0.01$). The margin in mean series score is reported descriptively without an additional significance claim.

Across sides, the heterogeneous pool reached 95.45\% on Team~A and 87.88\% on Team~B, while scoring 75.00\% against both held-out learned opponents and held-out legacy scripted opponents. Notably, 66.7\% of series in which the controller dropped Game~1 ended in successful series comebacks, directly reflecting the value of post-episode belief updates. The pure finite-state pool also outperformed every individual fixed candidate (85.98\% score, 100.00\% on legacy scripted opponents), confirming that orchestration benefits both interpretable and mixed portfolios. Oracle rows in Table~\ref{tab:bo3} denote hindsight upper bounds rather than deployable baselines.

Selector ablations (Table~\ref{tab:ablation}) further isolate the value of trajectory-summary evidence: compared with outcome-only updates (+1.59 percentage points LORO gain with 1.91\% rule harm), Bayesian tree-ensemble updates lift LORO gain to +5.45 percentage points while reducing scripted-rule degradation to 0.00\%.

\paragraph{Configuration audit and prior validation.}
During development, a configuration audit uncovered an observation asymmetry that depressed the fixed learned baseline to 61.62\% on Team~B versus 86.87\% on Team~A; equalizing the observation setup raised Team~B to 79.29\% (+17.67 percentage points). For completeness, Table~\ref{tab:validation} also reports an earlier 112-series validation suite in which two full-pool variants reached 93.8\% and 94.2\% series scores (both achieving 89.3\% on Team~B and 68.8\% against held-out learned opponents). These validation numbers come from a separate split and are kept strictly distinct from the final 132-series held-out evaluation.

\begin{table}[t]
\centering
\caption{Cross-episode selector ablations. $\Delta$ values report LORO gains over the Game-1 anchor (percentage points); rule harm is the percentage of scripted-rule matchups degraded.}
\label{tab:ablation}\scriptsize
\begin{tabular}{lrrr}\toprule
Selector & $\Delta$ all & $\Delta$ FSM & Rule harm\\\midrule
Outcome-only & 1.59 & 1.18 & 1.91\\
Bayesian logistic model & 4.71 & 3.09 & 0.00\\
\textbf{Bayesian tree ensemble} & \textbf{5.45} & \textbf{3.39} & \textbf{0.00}\\
Direct hybrid model & 4.97 & 3.28 & 0.00\\
\bottomrule\end{tabular}
\end{table}

\begin{table}[t]
\centering
\caption{Earlier 112-series validation suite (separate from the 132-series held-out benchmark).}
\label{tab:validation}\scriptsize
\begin{tabular}{lrrr}\toprule
Method family & Series score & Team B & Held-out learned\\\midrule
Full ensemble A & 93.8 & 89.3 & 68.8\\
Full ensemble B & 94.2 & 89.3 & 68.8\\
Best individual candidate & 92.0 & 85.7 & 50.0\\
Finite-state ensemble & 88.8 & 82.1 & 50.0\\
Finite-state specialist & 88.8 & 83.9 & 50.0\\
Fixed learned baseline & 87.5 & 83.9 & 50.0\\
Candidate 5 & 86.6 & 85.7 & 50.0\\
Hybrid baseline & 85.3 & 85.7 & 25.0\\
\bottomrule\end{tabular}
\end{table}

\begin{table*}[t]
\centering
\caption{Held-out BO3 evaluation (132 series across 33 opponent instances). All entries are percentages.}
\label{tab:bo3}\small
\begin{tabular}{lrrrrrr}\toprule
Method & BO3 win & Score & Team A & Team B & Held-out learned & Legacy scripted\\\midrule
Specialist B & 81.06 & 81.44 & 81.82 & 80.30 & 56.25 & \textbf{100.00}\\
Candidate 2 & 81.06 & 82.20 & 87.88 & 74.24 & 50.00 & \textbf{100.00}\\
Fixed baseline & 81.82 & 82.95 & 86.36 & 77.27 & 68.75 & 75.00\\
Candidate 4 & 84.85 & 85.23 & \textbf{95.45} & 74.24 & 43.75 & \textbf{100.00}\\
Candidate 5 & 84.85 & 85.61 & 86.36 & 83.33 & 68.75 & 75.00\\\midrule
Pure finite-state pool & 84.85 & 85.98 & 84.85 & 84.85 & 56.25 & \textbf{100.00}\\
\textbf{Heterogeneous pool} & \textbf{91.67} & \textbf{92.05} & \textbf{95.45} & \textbf{87.88} & \textbf{75.00} & 75.00\\\midrule
Oracle, finite-state pool & 96.97 & --- & --- & --- & --- & ---\\
Oracle, expanded pool & 99.24 & --- & --- & --- & --- & ---\\
\bottomrule\end{tabular}
\end{table*}

\section{Implementation Verification and Limitations}
\begin{figure}[t]
\centering\includegraphics[width=\columnwidth]{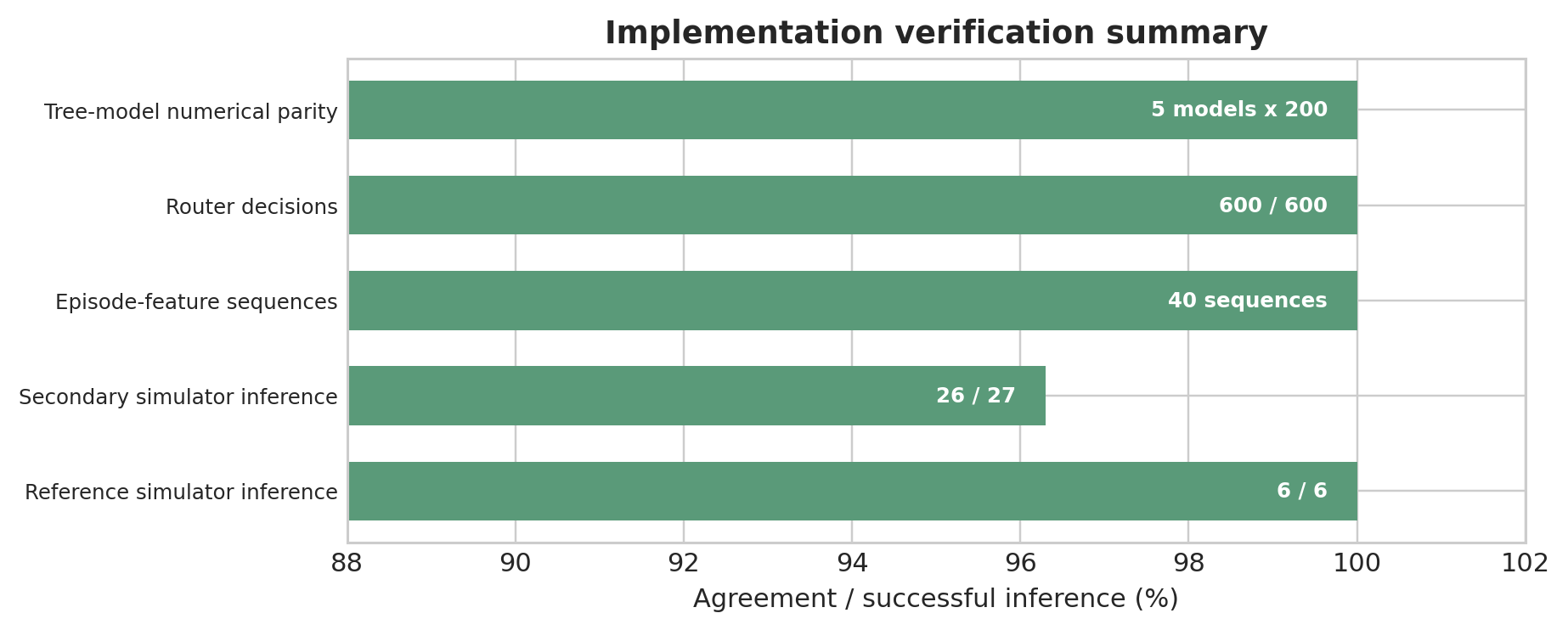}
\caption{Agreement and inference success rates across the implementation verification suite.}
\label{fig:verificationfig}
\end{figure}

To verify deployment fidelity, the controller was ported to a native implementation and audited against the research reference (Table~\ref{tab:verification} and Fig.~\ref{fig:verificationfig}; platform-specific identifiers and system interfaces are omitted). Agreement was exact across all 3,382 action decisions and all 600 router decisions, while five tree models matched within $6.66\times10^{-16}$ across 200 samples each and episode-feature extraction matched within $5.96\times10^{-8}$ across 40 sequences. Outcome inference succeeded in all 6 reference-simulator cases and 26 of 27 secondary-simulator cases; the single missed case traced to an undelivered terminal event following a simultaneous elimination.

\begin{table}[t]
\centering
\caption{Implementation verification results comparing the native port against the research reference.}
\label{tab:verification}\scriptsize
\begin{tabularx}{\columnwidth}{Xrr}\toprule
Check & Scope & Result\\\midrule
Action parity & 3,382 decisions & 100.00\%\\
Tree-model parity & 5 models $\times$ 200 samples & max error $6.66\times10^{-16}$\\
Router parity & 600 decisions & 600/600\\
Feature collection & 40 sequences & max error $5.96\times10^{-8}$\\
Secondary simulator & 27 inferences & 26/27\\
Reference simulator & 6 inferences & 6/6\\
Single-episode reference run & 48 games & 60.42\%\\
Official-format reference run & 6 games & 5 wins, 1 loss\\
\bottomrule\end{tabularx}
\end{table}

\paragraph{Limitations.}
Several scope boundaries qualify these findings. Both evaluations rely on a single simulator and finite held-out suites; the BO3 benchmark spans 33 opponent instances, meaning side-specific and held-out-cohort estimates draw on modest subsets. Furthermore, because per-run confidence intervals, randomization seeds, and full simulator artifacts are not included in this public release, these results should be read as controlled simulation evidence rather than universal guarantees. Future work should release a sanitized benchmark protocol with uncertainty intervals and validate orchestration across additional simulation fidelities.

\section{Conclusion}
We studied adaptive policy orchestration across two temporal boundaries in partially observed BVR air-combat simulation. Within an episode, binding timed finite-state specialists to an explicit shared state contract makes mid-engagement handoffs practical and improves Team~B balance, yet partial-history uncertainty limits aggregate single-episode gains over the strongest fixed baseline. Across episodes, full-trajectory evidence enables Bayesian opponent inference and finite-horizon series planning to shine, lifting BO3 win rate to 91.67\% and series score to 92.05\% across 132 held-out matches. The overarching lesson is clear: effective adaptation requires matching the switching boundary to the timescale at which opponent evidence becomes reliable.

\FloatBarrier
\appendix
\section{Simulation Environment: Scope and Motion Models}\label{app:environment}
The simulation models partially observed BVR engagements involving opposing aircraft, onboard radar sensing, team-level track sharing, and radar-guided missiles. At discrete time steps, agents issue flight, sensor, and weapon commands while the environment integrates kinematics and evaluates engagement outcomes.

Aircraft dynamics follow a three-degree-of-freedom model parameterized by Mach- and altitude-indexed performance tables, with climb, turn, acceleration, and deceleration interpolated across table entries. Missile flight uses a three-degree-of-freedom point-mass model incorporating tabulated aerodynamic limits and drag, staged thrust and mass depletion, and guidance transitioning from track-supported mid-course flight to terminal seeker capture.

\bibliographystyle{plain}
\balance
\bibliography{references}
\end{document}